\documentclass[letterpaper]{article}
\newif\ifpubliccopy
\publiccopytrue
\newcommand{\PaperTitle}{AutoRSI: Recursive Self-Improvement for End-to-End Autonomous Driving}
\newcommand{\PaperShortTitle}{\PaperTitle}

\usepackage{microtype}
\usepackage{graphicx}
\usepackage{subcaption}
\usepackage{booktabs}
\usepackage[hyperfootnotes=false]{hyperref}
\usepackage{placeins}

\ifpubliccopy
  \usepackage[preprint]{icml2027}
  \usepackage[most]{tcolorbox}
  \usepackage{needspace}
  \definecolor{FrontBg}{HTML}{F1F4F7}
  \definecolor{FrontInk}{HTML}{1C2B33}
  \definecolor{FrontLink}{HTML}{0064E0}
  \hypersetup{pdftitle={\PaperTitle},pdfsubject={Preprint},pdfauthor={},urlcolor=FrontLink}
\else
  \usepackage{icml2027}
\fi
\usepackage{tabularx,colortbl}
\definecolor{ResultsHeader}{HTML}{E9EFF5}
\definecolor{ResultsGroup}{HTML}{F2F5F8}
\definecolor{ResultsOurs}{HTML}{DCEEFF}
\usepackage{amsmath,amssymb,mathtools,amsthm}
\usepackage[capitalize,noabbrev]{cleveref}
\icmltitlerunning{\PaperShortTitle}

\begin{document}
% Keep the overview directly after the abstract, above both text columns.
\twocolumn[{%
  % Keep the opening figure and the introduction in place as the abstract grows.
  \vspace*{-24pt}%
  % Public preprint only. The anonymous entry point never reads this file.
% Background and spacing adapted from the local FAIR preprint title block.
% Copyright (c) Meta Platforms, Inc. and affiliates. See LICENSE-FAIR.
\newcommand{\FirstAuthor}{Jiwei Yang}
\newcommand{\SecondAuthor}{Zhengxian Chen}
\newcommand{\ThirdAuthor}{Pengyi Xiao}
\newcommand{\FourthAuthor}{Chaosheng Huang}
\newcommand{\FifthAuthor}{Jun Li}
\newcommand{\AuthorAffiliation}{School of Vehicle and Mobility, Tsinghua University}
\newcommand{\AuthorEmail}{chenzhengxian@tsinghua.edu.cn}
\newcommand{\CodeURL}{https://github.com/NoctYang/AutoRSI}
\hypersetup{pdfauthor={\FirstAuthor, \SecondAuthor, \ThirdAuthor, \FourthAuthor, \FifthAuthor}}

% All five authors share one affiliation. Only contribution marks appear in the byline.
\newcommand{\PublicNotice}[1]{%
  {\normalsize\AuthorAffiliation\par}
  {\small\textsuperscript{\textdagger}Equal contribution\quad
   \textsuperscript{*}Corresponding author\par}
  \bigskip
  {\normalfont\normalsize\color{FrontInk}End-to-end driving models rely heavily on large datasets but make limited use of their own planning experience. Can they continue to improve without collecting new driving data? AutoRSI is a framework for recursive self-improvement in end-to-end autonomous driving. Its Future Motion Encoder (FME) maps current observations to a representation of future motion, enabling the planner to retrieve past driving experiences relevant to the current scene. Simulation-verified trajectories from these experiences guide the search for new plans, while a Recursive Score Corrector (RSC) learns to reduce bias in candidate scores. In each round, the updated planner revisits the same training scenes and adds better trajectories to memory. Its selection errors guide the training of the next corrector. Experiments on the NAVSIM benchmark show that after four recursive updates, all three planners achieve a mean PDMS above 96 on NAVTEST, with the highest mean 96.3 PDMS and 92.4 EPDMS.
\par}
  \bigskip
  {\small\textbf{Date:} \today\par
    \textbf{Correspondence:} \SecondAuthor\enspace
       \href{mailto:\AuthorEmail}{\AuthorEmail}\par
    \textbf{Code:} \href{\CodeURL}{\CodeURL}\par}%
}
\begin{tcolorbox}[enhanced,frame hidden,boxrule=0pt,colback=FrontBg,
  arc=10pt,left=0.5cm,right=0.5cm,top=0.38cm,bottom=0.38cm,
  before skip=0pt,after skip=0pt]
  \setlength{\parindent}{0pt}
  \setlength{\parskip}{0pt}
  {\noindent\fontsize{14}{16}\selectfont\bfseries \PaperTitle\par}
  \medskip
  {\normalsize\bfseries
    \FirstAuthor\textsuperscript{\textdagger},
    \SecondAuthor\textsuperscript{\textdagger,*},
    \ThirdAuthor,
    \FourthAuthor,
    \FifthAuthor\par}
  \smallskip
  \begingroup
    \let\footnotetext\PublicNotice
    \printAffiliationsAndNotice{}
  \endgroup
\end{tcolorbox}

  \vskip 0.12in
  \noindent\begin{minipage}{\textwidth}
    \captionsetup{type=figure}
    % Landscape artwork shared by both entry points.
  \centering
  \includegraphics[width=\textwidth]{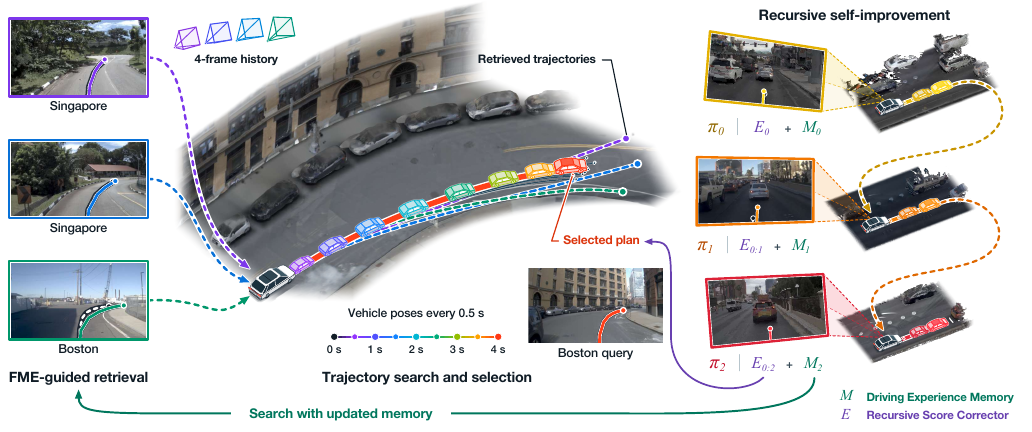}
  \caption{\textbf{Trajectory retrieval and recursive training.}
  For the Boston turn, three retrieved trajectories (left) guide the search (center).
  Colored cars mark the selected plan at 0.5-second intervals.
  On the right, a trajectory stored in one round guides the search in a different training log in the next.
  Each round adds verified trajectories to the driving experience memory $M$ and trains a new recursive score corrector $E$.}
  \label{fig:overview}
  \end{minipage}\par
  \vskip 0.09in
}]
\pagestyle{plain} % Keep the page number only throughout the preprint.
\flushbottom
\setlength{\parskip}{6pt plus 3pt minus .45pt}
\clubpenalty=10000
\widowpenalty=10000
\brokenpenalty=2500
\section{Introduction}
\label{sec:intro}

End-to-end driving models learn to plan a vehicle's trajectory directly from sensor observations. Advances in visual representation learning, generative trajectory modeling, and candidate scoring have improved planning in complex traffic scenes \citep{hu2023uniad,kirby2026registers,wang2026chainflow}.

Yet most planners still learn primarily from recorded drives. Once training ends, the decisions a planner makes and the mistakes they reveal often go unused. As the planner improves, it becomes harder to find new examples that expose its remaining weaknesses.

\emph{Can an end-to-end driving system improve recursively by learning from its own decisions without collecting \mbox{new driving logs?}}

In recursive self-improvement (RSI), each updated model helps generate training examples for its successor. Language models and agents can revisit the same problems, learn from feedback on their attempts, and explore new solutions in later rounds \citep{zelikman2022star,singh2024beyond,qu2024rise}. Driving agents have also used past decisions and failures to guide subsequent behavior \citep{wen2024dilu,xing2026drivevla}. For a planner, the question is whether a maneuver overlooked in one scene can guide its search in another.

For a car approaching a bend, the driving log records when the driver braked and how fast the car entered the turn. A simulator can vary both choices and evaluate the resulting trajectories against the same recorded traffic \citep{dauner2024navsim,rao2026drivesta}. Each new trajectory can thus provide additional supervision even when the logs stay fixed.

Some of this supervision lies in the trajectories a planner already generates. The simulator evaluated all 64 trajectories that DriveSTA proposed in each of 85,109 NAVSIM training scenes. In \textbf{26,127 scenes (30.7\%)}, a rejected trajectory achieved a higher PDM score (PDMS) in simulation than the one DriveSTA selected. Each such error offers two learning signals. The overlooked trajectory suggests a maneuver worth trying in a similar situation. The difference between predicted and simulated scores identifies which candidates the planner overestimated or underestimated.

\textbf{AutoRSI} is a framework for recursive self-improvement in end-to-end autonomous driving. It draws on past mistakes to guide trajectory search and selection (\cref{fig:overview}). To identify relevant experience, the \textbf{Future Motion Encoder (FME)} learns to map two scenes to nearby representations when the drivers' subsequent trajectories are similar. Given a short history of camera observations and the current ego state, the planner uses this representation to retrieve past scenes and guide its search with trajectories verified in those scenes.

Generating a better trajectory does not guarantee that the planner will select it \citep{rao2026drivetto}. The \textbf{Recursive Score Corrector (RSC)} uses the future motion representation, candidate trajectories, and base scorers' predictions to estimate how much to adjust each score. The training loss for each new corrector assigns more weight to scenes in which the previous planner missed a higher-scoring candidate.

\textbf{Each updated planner generates experience for the next round.} For example, a trajectory that brakes earlier at one bend can guide the search at a second bend. If a new trajectory scores higher in simulation than the best one stored for the second bend, the memory retains both. The new trajectory can then guide search at a third bend. A new corrector learns from the current round's candidates and simulation scores. The planner averages the predictions of the new and earlier correctors. As the planner revisits the same logs, both the maneuvers it explores and the mistakes it learns from can change. The base planners remain frozen throughout. At test time, the memory and correctors are fixed, and the system requires no future observations or simulation feedback.

After four recursive updates, all three planners achieve a mean PDMS above 96 on NAVTEST. DrivoR-Scale reaches \textbf{96.28} (+1.69), ChainFlow-VLA \textbf{96.32} (+1.47), and DriveSTA-Scale S2 \textbf{96.17} (+0.62). Gains are relative to each base planner. At matched budgets and corrector counts, the effect of recursion varies by planner and round.

The paper makes four contributions.
\begin{itemize}
  \item AutoRSI enables successive generations of a planner to produce new training examples from a fixed set of driving logs.
  \item FME learns from human trajectories to represent future motion for both experience retrieval and candidate scoring.
  \item The memory stores verified alternatives from past mistakes to guide search in other scenes and retains new improvements for later rounds.
  \item Each new RSC learns from the previous planner's selection errors and works alongside the score correctors trained in earlier rounds.
\end{itemize}

% Declare the wide float one page before its placement at the top of page 3.
% Queue this double-column float on page 2 for the top of page 3.
\begin{figure*}[!t]
  \centering
  \includegraphics[width=.971\textwidth]{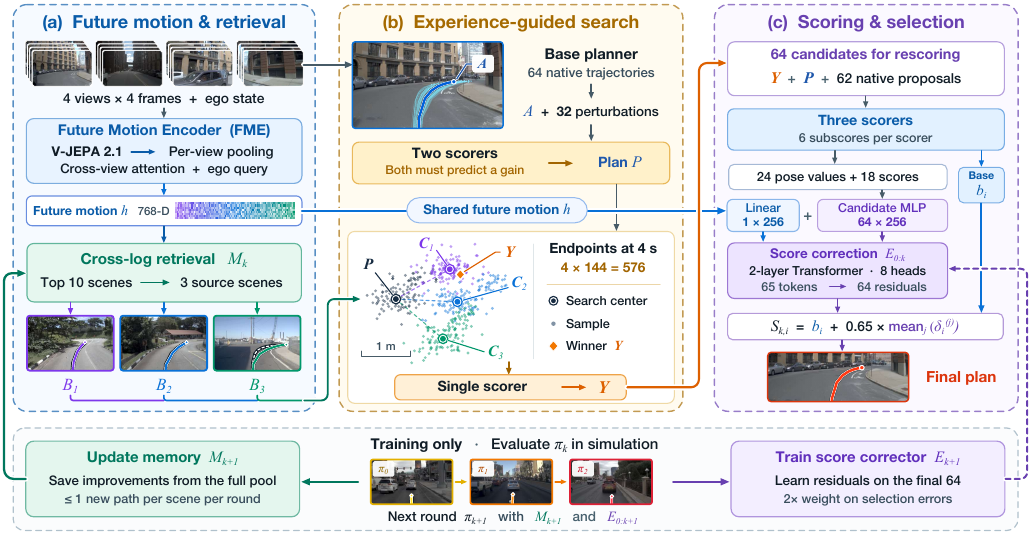}
  \caption{\textbf{AutoRSI architecture.}
  The future motion representation $h$ guides retrieval and score correction.
  Each point shows a sampled trajectory's endpoint at 4\,s, colored by search center.
  In this example, $P$ and three centers derived from the retrieved paths each contribute 144 samples.
  The single scorer selects $Y$ from the $C_1$ branch. After rescoring 64 candidates, the system retains $P$.
  The bottom row shows separate training logs.}
  \label{fig:architecture}
\end{figure*}

\section{Related Work}
\label{sec:related}

\subsection{Trajectory Search and Scoring}

Many end-to-end planners use a learned scorer to rank candidate trajectories \citep{kirby2026registers}. Planners use diffusion, autoregressive generation, and flow matching to generate and refine diverse proposals \citep{liao2025diffusiondrive,wang2026chainflow}. A single demonstration leaves the quality of alternative maneuvers unknown. Simulating variations of the recorded human trajectory provides additional supervision for both generation and scoring \citep{rao2026drivesta,li2026versatile}.

At test time, a scorer can guide the search for new candidates. A wider search may uncover better trajectories yet lead a single scorer to select a worse one. Accepting a change only when two scorers predict a gain can reduce such errors \citep{rao2026drivetto}. AutoRSI uses search as a source of training data. A rejected trajectory that outperforms the selected plan in simulation can guide search in another scene. The difference between predicted and simulated scores supplies a target for score correction.

\subsection{Retrieval via Future Motion Representations}

Driving agents retrieve past decisions to guide their behavior, expert demonstrations to initialize trajectory generation, and failure cases to adapt to specific driving situations \citep{wen2024dilu,ding2025realdrive,xing2026drivevla}. The value of a retrieved example depends on which aspects of the two scenes match. Visual features capture appearance and road layout, while motion representations help distinguish events such as turns, traffic queues, and cut-ins \citep{matuszka2026multimodal}.

Visually distinct scenes can call for similar maneuvers. Auto-JEPA predicts the ego vehicle's driving intent and uses it to retrieve candidates from a fixed collection of human trajectories \citep{yang2026autojepa}. In AutoRSI, human trajectories supervise the retrieval of past scenes. Built on a pretrained video encoder \citep{murlabadia2026vjepa}, FME learns to place scenes close together in the embedding space when the drivers follow similar trajectories. At inference, FME produces the retrieval query from past observations and the current ego state alone. The trajectories stored in memory come from the planner's own search and accumulate as it discovers better alternatives.

\subsection{Recursive Self-Improvement}

Language models and agents can learn from earlier attempts by retaining reflections in memory or training on solutions that pass verification \citep{shinn2023reflexion,zelikman2022star,singh2024beyond}. Each updated model can then generate new attempts and learn to recognize and correct its remaining errors \citep{qu2024rise}.

In autonomous driving, agents can draw on past decisions by reflecting on their outcomes or using world models to assess their consequences \citep{wen2024dilu,yang2026evoad}. In perception tasks, errors that persist after each training round can guide the generation of new driving scenes \citep{yao2026drivedreamer}.

AutoRSI applies recursive self-improvement to trajectory search and selection on a fixed set of driving logs. Each round adds verified alternatives to memory and trains a new RSC to correct scoring errors. The updated planner then generates the next round of experience. Its search determines which trajectories receive simulation feedback, and its selection errors determine which scenes receive greater weight in the next round of training.

\section{Method}
\label{sec:method}

\subsection{Overview}
\label{sec:overview}

Given a history of multi-view images $I$ and the current ego state $s$, including the navigation command, the planner predicts a trajectory $\tau=((p_t,\theta_t))_{t=1}^{T}$ for scene $x=(I,s)$. Each pose gives position $p_t\in\mathbb R^2$ and heading $\theta_t$ in the current ego frame. The trajectory spans four seconds with $T=8$ poses at 0.5\,s intervals. The simulated PDM score is $R_x(\tau)\in[0,100]$ \citep{dauner2024navsim}.

AutoRSI uses a single future motion representation to identify relevant past experiences and to correct candidate scores in the current scene (\cref{fig:architecture}). The system at round $k$ is
\begin{equation}
  \pi_k=(\Phi,\mathcal F,\mathcal M_k,E_{0:k}).
  \label{eq:policy}
\end{equation}
Here $\Phi$ denotes the frozen base planner and scorers, $\mathcal F$ the Future Motion Encoder (FME), $\mathcal M_k$ the memory, and $E_{0:k}$ the score correction models learned so far.

The base planner's selection errors populate the initial memory $\mathcal M_0$. Retrieval and search with $\mathcal M_0$ yield the candidate lists for training $E_0$. Together these components form $\pi_0$. In each round, $\pi_k$ selects a trajectory for each training scene before simulation provides feedback. AutoRSI then updates the memory and trains a new score correction model. The resulting planner $\pi_{k+1}$ collects experience for the next round.

\subsection{Learning Future Motion Representations}
\label{sec:fme}

\paragraph{Which past experiences are relevant?}
Drivers adjust their speed and steering to the road, nearby traffic, and their own motion. Turns at visually different junctions can have similar radii and entry speeds. At the same junction, a stopped vehicle can change when a driver brakes. AutoRSI uses the similarity of human trajectories as a proxy for the relevance of past scenes, then assesses each maneuver in the current traffic context.

\paragraph{Pairing scenes across logs.}
For two trajectories in their respective ego frames, the mean distance between positions at matching times is
\begin{equation}
  D(\tau,\tau')=\frac{1}{T}\sum_{t=1}^{T}\|p_t-p'_t\|_2 .
  \label{eq:ade}
\end{equation}
Here $g_i$ denotes the human trajectory in scene $i$ and $d_{ij}=D(g_i,g_j)$. For each anchor $i$, eligible partners come from other logs, share its navigation command, and satisfy $d_{ij}\leq 0.5$\,m. The selected partner minimizes
\begin{equation}
  d_{ij}+\|v_i-v_j\|_2+0.5\|a_i-a_j\|_2 ,
  \label{eq:pair}
\end{equation}
where $v$ and $a$ are planar velocity and acceleration in SI units. Multiple anchors may share a partner. Frame continuity checks and a held-out retrieval gallery leave 84,069 anchors. The 778 anchors without a match within 0.5\,m retain their weak pairs from a preliminary one-to-one matching across logs with the same command but no distance cutoff.

\begin{figure}[!t]
  \centering
  \includegraphics[width=\columnwidth]{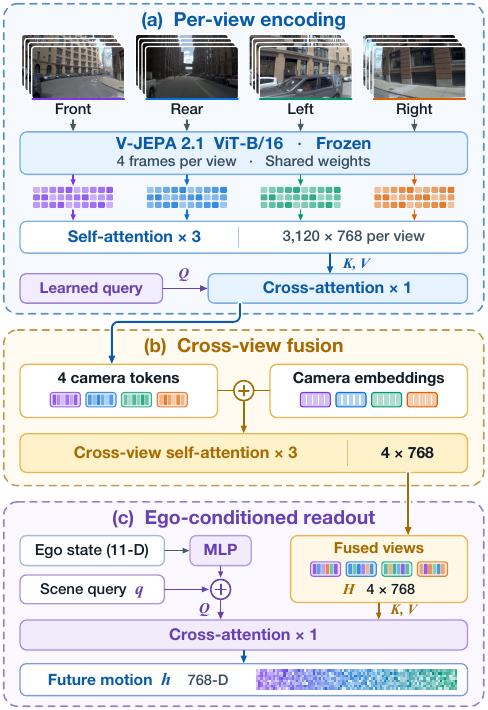}
  \caption{\textbf{Future Motion Encoder (FME).}
  A shared video backbone and attention pooler summarize each four-frame clip into one camera token. After cross-view fusion, an ego-conditioned query reads the four tokens to produce the 768-dimensional future motion representation $h$.}
  \label{fig:fme}
\end{figure}

\paragraph{Encoder.}
As shown in \cref{fig:fme}, a shared, frozen V-JEPA~2.1 ViT-B/16 backbone \citep{murlabadia2026vjepa} encodes four frames from each of the front, rear, left, and right cameras. At $832\times480$ pixels, each clip yields 3,120 spatiotemporal tokens of width 768. A shared pooling module applies three self-attention layers within each view, followed by cross-attention from one learned query. This gives one vector $u_c$ per camera. FME adds camera embeddings $e_c$ and fuses the four views with three self-attention layers. A learned query $q$ conditioned on the ego state reads the fused features,
\begin{equation}
\begin{aligned}
 H&=\operatorname{SA}^{3}([u_c+e_c]_{c=1}^{4}),\\
 h&=\operatorname{CA}(q+\operatorname{MLP}(s),H)\in\mathbb R^{768}.
\end{aligned}
\label{eq:fme}
\end{equation}
The attention blocks include residual connections and feed-forward layers. The planner uses the frozen FME checkpoint from epoch 7. The vector $h$ serves as a memory key or a retrieval query. In the final comparison, each candidate attends to a projection of $h$. For example, evidence of braking may help the model recognize when a scorer overvalues a constant-speed trajectory.

\paragraph{Learning objective.}
The mean squared error $\mathcal L_{\rm align}$ aligns the representations of paired scenes. A full batch contains 384 pairs with $N=768$ distinct scenes. For each scene $i$, feature and trajectory distances define two distributions over all $j\ne i$,
\begin{equation}
\begin{aligned}
 p_{ij}&=\operatorname{softmax}_{j\ne i}
   \big(-\operatorname{MSE}(h_i,h_j)/0.1\big),\\
 q_{ij}&=\operatorname{softmax}_{j\ne i}(-d_{ij}/\sigma),
 \qquad \sigma=0.5\,\mathrm{m}.
\end{aligned}
\label{eq:fme-distributions}
\end{equation}
The positive set $\mathcal P_i$ includes designated partners in either direction whenever both occur in the batch, including weak pairs. For scene $i$ with assigned batch partner $j_i$, the set also includes scenes from other logs with the same command if $d_{ij}\leq\min(0.5\,\mathrm{m},d_{i j_i}+0.25\,\mathrm{m})$. Multi-positive InfoNCE \citep{oord2018cpc} rewards the total probability on $\mathcal P_i$. A ranking loss matches the full distribution of trajectory similarities,
\begin{equation}
\begin{aligned}
\mathcal L_{\rm NCE}&=-\frac1N\sum_i\log\sum_{j\in\mathcal P_i}p_{ij},\\
\mathcal L_{\rm rank}&=-\frac1N\sum_i\sum_{j\ne i}q_{ij}\log p_{ij}.
\end{aligned}
\label{eq:motion-loss}
\end{equation}
A training-only projector maps $h$ through a 2,048-unit hidden layer to $z\in\mathbb R^{256}$. SIGReg regularizes the batch of projected vectors \citep{balestriero2025lejepa}. Following SADL \citep{sun2026sadl}, an auxiliary term constrains $h$ when it retains or transmits too little variation to support the projected distribution. This term blocks gradients through $z$. The full objective is
\begin{equation}
\begin{aligned}
\mathcal L_{\rm FME}={}&\mathcal L_{\rm align}
 +0.20\mathcal L_{\rm NCE}+0.10\mathcal L_{\rm rank}\\
 &+0.03\mathcal L_{\rm SIGReg}+0.01\mathcal L_{\rm supply}.
\end{aligned}
\label{eq:fme-loss}
\end{equation}

\subsection{Building and Retrieving Driving Experience}
\label{sec:memory}

\paragraph{Initial memory.}
Each base planner has its own memory and score correction models. In training scene $i$, the simulator evaluates all 64 native proposals $\mathcal N_i$. The planner selects $A_i$, and $B_i^0$ denotes the best proposal in simulation. The scene enters $\mathcal M_0$ only if
\begin{equation}
 R_{x_i}(B_i^0)>R_{x_i}(A_i)+\epsilon ,
 \qquad \epsilon=10^{-4}.
 \label{eq:init-memory}
\end{equation}
Each entry stores $h_i$, $s_i$, $A_i$, and a trajectory list starting with $B_i^0$, along with scores and source logs. Human trajectories supervise matching. The planner generates the stored alternatives. The initial memories contain 32,332 scenes for DrivoR-Scale, 32,172 for ChainFlow-VLA, and 26,127 for DriveSTA-Scale S2.

\paragraph{From ten neighbors to three sources.}
Given the initial plan $P$ from \cref{sec:search}, the planner retrieves the ten nearest scenes by $\|h-h_i\|_2^2$, allowing one per log. It keeps scenes with the same command and $\|v-v_i\|_2\leq1$\,m/s, then selects the three with the smallest $D(P,A_i)$. If necessary, it expands the search in feature space and finally relaxes the speed constraint. Sources always have distinct logs and the same command. Thus $A_i$ helps identify similar past choices, while the stored alternatives guide changes to $P$.

During training, retrieval excludes the query log and any trajectory whose construction depended on that log through earlier retrievals. The planner uses all eligible trajectories from the three selected scenes. A scene with several records thus occupies one retrieval slot but can contribute multiple search directions.

\subsection{Experience-Guided Trajectory Search}
\label{sec:search}

\paragraph{Initial plan.}
The planner perturbs longitudinal acceleration and yaw rate around the base planner's choice $A$ to generate 32 candidates. DrivoR and ChainFlow compare each $\tau$ with $A$ alongside the same 62 native proposals. For reference $r$, the joint gain is
\begin{equation}
 G(\tau,r)=\min_{m\in\{\mathrm{DR},\mathrm{CF}\}}
 \big[S_m(\tau)-S_m(r)\big],
 \label{eq:joint-gain}
\end{equation}
where $S_m$ is model $m$'s predicted score. The candidate with the largest positive $G(\tau,A)$ becomes $P$. If no candidate improves on $A$ under both scorers, the planner keeps $A$.

\paragraph{Search centers.}
Even small differences in road boundaries or the positions of other vehicles can affect the feasibility of a retrieved trajectory $B_j$. The planner moves $P$ toward $B_j$ by a common fraction across all eight poses. With $\Delta_j=B_j-P$ and angular differences wrapped to $[-\pi,\pi]$, the search center is
\begin{equation}
\begin{aligned}
 d_j^p&=\max_t\|\Delta_{j,t}^{xy}\|_2,\quad
 d_j^\theta=\max_t|\Delta_{j,t}^\theta|,\\
 \alpha_j&=\min\left(1,\frac{1.25\,\mathrm{m}}{d_j^p},
                      \frac{0.075\,\mathrm{rad}}{d_j^\theta}\right),\\
 C_j&=P+\alpha_j\Delta_j .
\end{aligned}
\label{eq:bounded}
\end{equation}
A zero displacement imposes no bound. The planner retains $P$ as a search center alongside all $L_k(x)$ centers $C_j$ derived from memory. Using one scale for all poses preserves the relative size of the adjustments over time.

% Queue just before the page break for a left-column placement on page 6.
\begin{figure}[!t]
  \centering
  \includegraphics[width=\columnwidth]{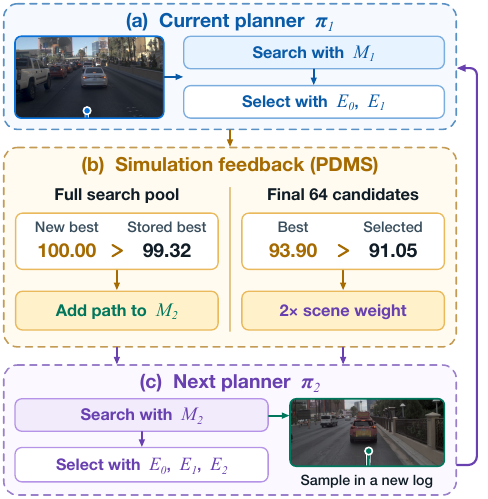}
  \caption{\textbf{One recursive update with DriveSTA.}
  In (b), the search finds a trajectory scoring 100.00, above the previous best of 99.32. The path enters memory. The selected plan scores 91.05, below the best of the final 64 (93.90), so this scene receives twice the weight when training $E_2$. In (c), the new record guides a sample in a different driving log.}
  \label{fig:recursive-update}
\end{figure}

\paragraph{Search and refinement.}
At each center, the planner first samples eight variations of each of four types. These shift the endpoint, adjust the interior path, change the timing along the path, or perturb the controls. The joint gain relative to $P$ identifies up to four distinct improving probes. Their perturbations guide 16 further samples. The planner also draws 64 control variations in opposite pairs.

DriveSTA alone scores the 112 candidates per center. The planner draws 32 smaller control perturbations around each center's best candidate. DriveSTA then scores all samples together with $P$. The search winner $Y$ defaults to $P$ if none scores higher. The final selection follows the rule in \cref{sec:rsc}.

Each center accounts for $32+16+64+32=144$ samples. Including the 32 initial perturbations, the number of additional samples is
\begin{equation}
 N_k(x)=32+144\big(1+L_k(x)\big).
 \label{eq:budget}
\end{equation}
With $\mathcal M_0$, the three sources supply one trajectory each, yielding $32+576$ samples. Later rounds can add centers as the memory grows. The recursion ablation matches this budget for each scene.

\subsection{Recursive Score Corrector}
\label{sec:rsc}

The final list $\mathcal C_k(x)$ combines $Y$, $P$, and the top 31 native proposals from each of DriveSTA and ChainFlow. It retains all 64 slots, including duplicates. DrivoR, ChainFlow, and DriveSTA rescore this same list. The base score for candidate $i$ is
\begin{equation}
 b_i=0.25S_i^{\rm DR}+0.25S_i^{\rm CF}+0.50S_i^{\rm STA}.
 \label{eq:base-score}
\end{equation}
All three scorers remain frozen. Each predicts six quantities related to at-fault collisions, drivable area compliance, time to collision, ego progress, comfort, and driving direction. The predicted NAVSIM v1 score combines the first five. The Recursive Score Corrector (RSC) receives all six predictions from each model.

\paragraph{Score correction with future motion.}
For each $\tau_i$, the RSC concatenates 24 pose coordinates and 18 predictions into $f_i\in\mathbb R^{42}$ and standardizes $f_i$ and $h$ with training statistics. An MLP produces a 256-dimensional token per candidate. A linear projection of the retrieval vector $h$ completes the sequence,
\begin{equation}
 U=[\operatorname{MLP}(\tilde f_1),\ldots,
 \operatorname{MLP}(\tilde f_{64}),W_h\tilde h+b_h],
 \label{eq:rsc-tokens}
\end{equation}
where tildes denote standardization. Two Transformer layers with eight heads and a feed-forward width of 1,024 process $U\in\mathbb R^{65\times256}$. Candidates attend to one another and to the future motion token. Layer normalization and a linear readout on the first 64 tokens yield corrections $\delta_i$.

\paragraph{Learning from selection errors.}
Each RSC predicts the residual $r_i=R_x(\tau_i)-b_i$. Positive values indicate underestimation. All 64 candidates per scene contribute to the loss for minibatch $\mathcal B$,
\begin{equation}
\begin{aligned}
 \ell(x)&=\frac{1}{64}\sum_{i=1}^{64}
       \left(\frac{\delta_i-r_i}{10}\right)^2,\\
 \mathcal L_{\rm RSC}
 &=\frac{\sum_{x\in\mathcal B}w(x)\ell(x)}
         {\sum_{x\in\mathcal B}w(x)} .
\end{aligned}
\label{eq:rsc-loss}
\end{equation}
Errors are in units of ten PDMS points. Training $E_0$ lasts 25 epochs with $w(x)=1$. For $E_{k+1}$, the loss doubles a scene's weight if any final candidate outscores the actual output $\hat\tau_k$ of $\pi_k$,
\begin{equation}
 w_k(x)=1+\mathbb I\!\left[
 \max_{\tau\in\mathcal C_k(x)}R_x(\tau)>R_x(\hat\tau_k)+\epsilon
 \right].
 \label{eq:scene-weight}
\end{equation}

\paragraph{Final selection.}
The planner retains all correctors and averages their predictions on the current list. The score at round $k$ is
\begin{equation}
 S_{k,i}=b_i+\frac{0.65}{k+1}\sum_{j=0}^{k}\delta_i^{(j)} .
 \label{eq:corrected-score}
\end{equation}
The planner selects the candidate with the highest $S_{k,i}$ if it outscores $Y$ by more than $\epsilon$. Otherwise, it keeps $Y$.

% Queue the two-column table for the page that opens the experiments.
\ifpubliccopy% One full-width float. Values are ordered NC, DAC, TTC, Comfort, EP, PDMS.
% All published scores are as displayed in Table 1 of Rao et al. (DriveSTA).
% The final row is the mean over search seeds 42, 43, and 44 of the ChainFlow policy at round four.
\begin{table*}[!t]
  \centering
  \caption{\textbf{Planning performance on NAVTEST (NAVSIM v1).}
  Baseline scores follow \citet[Table~1]{rao2026drivesta}. Input counts distinct camera views (C) at inference. L denotes a LiDAR point cloud. Training data and inference budgets vary by method. \textbf{Bold} marks the best value in each column, including ties at the displayed precision. The second-highest PDMS is \underline{underlined}.}
  \label{tab:navtest}
  \begingroup
  \small
  \setlength{\tabcolsep}{3.4pt}
  \setlength{\aboverulesep}{0pt}
  \setlength{\belowrulesep}{0pt}
  \renewcommand{\arraystretch}{1.12}
  \newcommand{\caminput}[1]{\mbox{$#1\mkern1.6mu{\times}\mkern1.6mu\mathrm{C}$}}
  \newcommand{\methodref}[1]{\hspace{0.2em}{\footnotesize\citep{#1}}}
  \newcommand{\methodgroup}[1]{\rowcolor{ResultsGroup}\multicolumn{9}{l}{\strut\itshape #1}\\}
  \begin{tabularx}{\textwidth}{l >{\raggedright\arraybackslash}p{44pt} >{\centering\arraybackslash}p{45pt} *{5}{>{\centering\arraybackslash}X} >{\centering\arraybackslash}p{41pt}}
    \toprule
    \rowcolor{ResultsHeader}
    \rule[-3.5pt]{0pt}{12.5pt}\textbf{Method} & \textbf{Reference} & \textbf{Input} & \textbf{NC} & \textbf{DAC} & \textbf{TTC} & \textbf{Comf.} & \textbf{EP} & \textbf{PDMS}\,$\uparrow$ \\
    \midrule
    \methodgroup{End-to-end planning}
    TransFuser\methodref{chitta2023transfuser} & TPAMI'23 & \caminput{3}\,+\,L & 97.7 & 92.8 & 92.8 & \textbf{100.0} & 79.2 & 84.0 \\
    DiffusionDrive\methodref{liao2025diffusiondrive} & CVPR'25 & \caminput{3}\,+\,L & 98.2 & 96.2 & 94.7 & \textbf{100.0} & 82.2 & 88.1 \\
    iPad\methodref{guo2026ipad} & RA-L'26 & \caminput{4} & 98.6 & 98.3 & 94.9 & \textbf{100.0} & 88.0 & 91.7 \\
    DriveSuprim\methodref{yao2026drivesuprim} & AAAI'26 & \caminput{3} & 98.6 & 98.6 & 95.5 & \textbf{100.0} & 91.3 & 93.5 \\
    DrivoR\methodref{kirby2026registers} & CVPR'26 & \caminput{4} & 99.0 & 98.9 & 96.7 & \textbf{100.0} & 90.0 & 93.7 \\
    RAP-DINO\methodref{feng2026rap} & ICLR'26 & \caminput{4} & 99.1 & 98.9 & 96.7 & \textbf{100.0} & 90.3 & 93.8 \\
    CLOVER\methodref{ang2026clover} & arXiv'26 & \caminput{4} & 99.1 & 99.0 & 96.9 & \textbf{100.0} & 91.7 & 94.5 \\
    DrivoR-Scale\methodref{kirby2026registers} & CVPR'26 & \caminput{4} & 99.1 & 99.2 & 96.9 & \textbf{100.0} & 91.6 & 94.6 \\
    DriveZero\methodref{he2026drivezero} & arXiv'26 & \caminput{4} & 99.0 & 99.2 & 96.0 & \textbf{100.0} & 93.1 & 94.8 \\
    FPD-Drive\methodref{chen2026fpddrive} & arXiv'26 & \caminput{4} & 99.2 & 99.5 & 97.5 & 99.9 & 91.3 & 94.9 \\
    DriveZero-Scale\methodref{he2026drivezero} & arXiv'26 & \caminput{4} & 99.2 & 99.4 & 97.3 & 99.9 & 92.5 & 95.3 \\
    FPD-Drive-Pro\methodref{chen2026fpddrive} & arXiv'26 & \caminput{4} & 99.3 & 99.3 & 97.4 & \textbf{100.0} & 93.1 & 95.5 \\
    \midrule
    \methodgroup{Vision-language-action models}
    UniVLA\methodref{wang2026univla} & ICLR'26 & \caminput{1} & 96.9 & 91.1 & 91.7 & 96.7 & 76.8 & 81.7 \\
    AutoVLA\methodref{zhou2025autovla} & NeurIPS'25 & \caminput{3} & 98.4 & 95.6 & \textbf{98.0} & 99.9 & 81.9 & 89.1 \\
    DriveVLA-W0\methodref{li2026drivevlaw} & ICLR'26 & \caminput{1} & 98.7 & 99.1 & 95.3 & 99.3 & 83.3 & 90.2 \\
    ReCogDrive\methodref{li2026recogdrive} & ICLR'26 & \caminput{1} & 97.9 & 97.3 & 94.9 & \textbf{100.0} & 87.3 & 90.8 \\
    FLARE-4B\methodref{xie2026flare} & arXiv'26 & \caminput{1} & 98.5 & 98.4 & 96.0 & \textbf{100.0} & 86.0 & 91.4 \\
    CLEAR\methodref{xing2026clear} & arXiv'26 & \caminput{1} & 99.1 & 98.8 & 97.2 & 99.6 & 89.7 & 93.7 \\
    ChainFlow-VLA\methodref{wang2026chainflow} & NeurIPS'26 & \caminput{4} & 99.2 & 99.0 & 97.2 & 99.9 & 91.9 & 94.8 \\
    \midrule
    \methodgroup{World models and video representations}
    World4Drive\methodref{zheng2025world4drive} & ICCV'25 & \caminput{3} & 97.4 & 94.3 & 92.8 & \textbf{100.0} & 79.9 & 85.1 \\
    DriveFuture\methodref{hong2026drivefuture} & arXiv'26 & \caminput{6} & 98.8 & 99.1 & 95.4 & \textbf{100.0} & 84.2 & 90.7 \\
    Auto-JEPA\methodref{yang2026autojepa} & arXiv'26 & \caminput{1} & 98.4 & 98.3 & 95.0 & \textbf{100.0} & 87.1 & 91.3 \\
    WA-JEPA\methodref{wang2026wajepa} & arXiv'26 & \caminput{4} & \textbf{99.5} & 98.3 & 97.7 & \textbf{100.0} & 85.0 & 91.8 \\
    Drive-JEPA\methodref{wang2026drivejepa} & arXiv'26 & \caminput{1} & 99.1 & 98.2 & 96.2 & 99.9 & 91.4 & 93.7 \\
    DriveSTA-Scale S2\methodref{rao2026drivesta} & arXiv'26 & \caminput{4} & 99.3 & 99.1 & 97.4 & \textbf{100.0} & 93.4 & \underline{95.6}\rule[-4.0pt]{0pt}{12.5pt} \\
    \midrule
    \rowcolor{ResultsOurs}
    \rule[-4pt]{0pt}{14.0pt}\textbf{AutoRSI} & --- & \caminput{4} & 99.4 & \textbf{99.6} & 97.8 & \textbf{100.0} & \textbf{94.3} & \textbf{96.3} \\
    \bottomrule
  \end{tabularx}
  \endgroup
\end{table*}
\fi
\subsection{Recursive Self-Improvement}
\label{sec:recursion}

With $\mathcal M_k$ fixed, $\pi_k$ runs once on all 85,109 training scenes. Freezing FME keeps future motion representations comparable across rounds. As memory grows, the same query can retrieve new maneuvers. Every RSC uses that query to evaluate the resulting candidates.

\paragraph{Accumulating trajectories.}
For scene $x$, the pool $\Omega_k(x)$ includes all native proposals, initial perturbations, search samples, and final candidates. Once $\hat\tau_k$ is fixed, simulation identifies the best trajectory $B_k^*$ in the pool. Its storage threshold is
\begin{equation}
 \rho_k(x)=
 \begin{cases}
 R_x(\hat\tau_k), & \mathcal M_k(x)=\varnothing,\\
 \max_{B\in\mathcal M_k(x)}R_x(B), & \text{otherwise},
 \end{cases}
 \label{eq:memory-threshold}
\end{equation}
where $\mathcal M_k(x)$ denotes the set of paths stored for $x$. If $R_x(B_k^*)>\rho_k(x)+\epsilon$, AutoRSI appends $B_k^*$ and keeps all earlier records. A new scene enters memory only if the planner missed a better path. For an existing scene, any improvement on the stored best qualifies, even if the planner selects it. Each scene gains at most one path per round until its best score reaches 100.

\paragraph{Learning the next decision rule.}
Memory updates draw on the full search pool. The weight in \cref{eq:scene-weight} depends only on the final 64 candidates. In \cref{fig:recursive-update}, the full search finds a perfect trajectory that the final list omits. This path enters memory. A different candidate in the final list triggers the higher weight. Had the planner selected the best of those 64, the scene would have kept unit weight and the same path would still have entered memory.

AutoRSI trains $E_{k+1}$ from scratch for 25 epochs on the final lists from $\pi_k$, keeping $E_{0:k}$ fixed. At the end of the full pass, the next planner incorporates both the updated memory and the new corrector,
\begin{equation}
 \pi_{k+1}=(\Phi,\mathcal F,\mathcal M_{k+1},E_{0:k+1}).
 \label{eq:next-policy}
\end{equation}
A maneuver discovered in one log can now guide search in another. The resulting choices determine the next round's training weights. At test time, a single fixed $\pi_k$ reads the training memory and selects a trajectory without future observations, simulation feedback, or memory updates.

\ifpubliccopy\else\fi
% Double-column Figure 5. Source and unrounded scores are in figure5_source.
\begin{figure*}[!t]
  \centering
  \includegraphics[width=\textwidth]{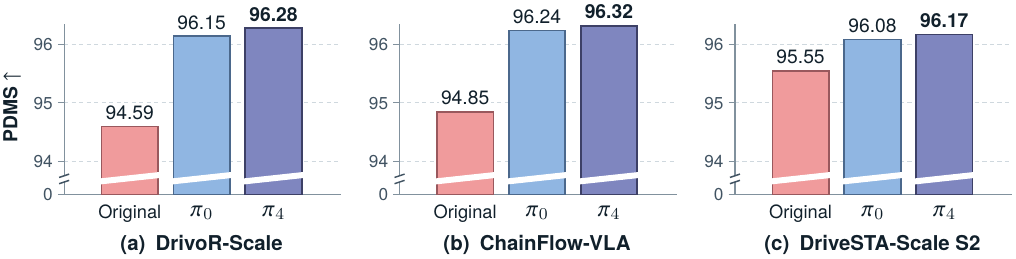}
  \caption{\textbf{AutoRSI across three base planners on NAVTEST.}
  Each panel compares the base planner with AutoRSI before ($\pi_0$) and after four updates ($\pi_4$).
  Means over search seeds 42, 43, and 44 are rounded only for display. All axes share the same break.}
  \label{fig:planner-comparison}
\end{figure*}

\section{Experiments}
\label{sec:experiments}
\subsection{Main Results on NAVTEST}
\label{sec:main-results}
\Cref{tab:navtest} compares planning performance on the 12,146 scenes of NAVTEST in NAVSIM v1 \citep{dauner2024navsim}. The metrics include no at-fault collisions (NC), drivable area compliance (DAC), time to collision (TTC), comfort (Comf.), ego progress (EP), and the aggregate PDM score (PDMS). Higher values are better for all six metrics.

The evaluation uses ChainFlow-VLA as the base planner and tests $\pi_4$ after four recursive updates. Scores are averaged over three search seeds (42, 43, and 44) with memory and score correctors fixed. AutoRSI achieves \textbf{96.3} PDMS, compared with 94.8 for the original ChainFlow-VLA checkpoint. The 1.47-point gain over the base planner, computed before rounding, reflects the full AutoRSI system.

Each planner has its own memory and independently trained score correctors. All three systems share the frozen FME and base scorers.

\ifpubliccopy\Needspace*{6\baselineskip}\fi
\paragraph{Results across planners.}
\Cref{fig:planner-comparison} compares three base planners with their respective AutoRSI systems.

After four updates, AutoRSI improves PDMS over the original DrivoR-Scale, ChainFlow-VLA, and DriveSTA-Scale S2 planners by 1.69, 1.47, and 0.62 points, respectively.

\begin{figure}[!t]
  \centering
  \includegraphics[width=\columnwidth]{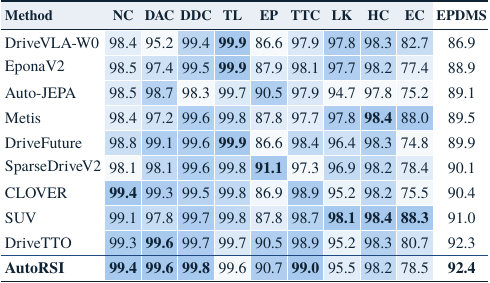}
  \caption{\textbf{NAVTEST EPDMS on 12,146 scenes.}
  Baselines follow \citet[Table~3]{rao2026drivetto}. Earlier NAVTEST runs informed the design. AutoRSI scores are means over seeds 42--44. Darker cells indicate higher component scores within a column. Bold marks column maxima, including ties.}
  \label{fig:epdms}
\end{figure}

\paragraph{Extended PDM score (EPDMS).}
The NAVSIM v2 variant reuses $\mathcal M_4$ without further recursive updates and scores candidates using only ChainFlow and DrivoR Nav2. It fuses the native ChainFlow plan (38\%) with the search output (62\%) and optimizes the speed profile along the fused path, reaching \textbf{92.4} EPDMS on NAVTEST (\mbox{\cref{fig:epdms}}).

\subsection{Ablation Studies}
\label{sec:ablations}

\Cref{tab:ablation}(a) traces the gains for DrivoR-Scale.

\paragraph{Search and selection.}
Initial search and FME-guided search add 0.22 and 0.60 PDMS points, respectively. RSC brings the largest gain (+0.73).

% One uninterrupted four-column grid across both text columns.
\begin{figure*}[!t]
  \centering
  \includegraphics[width=\textwidth]{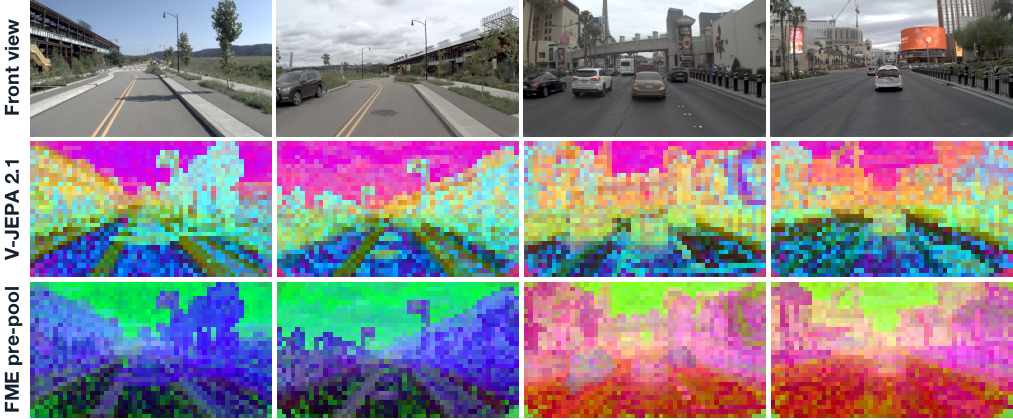}
  \caption{\textbf{Cross-log retrieval with FME.}
  Columns 1 and 2 show a road bend in Pittsburgh, and columns 3 and 4 show car following in Las Vegas. In each pair, the NAVVAL query is on the left and its nearest training scene is on the right. The two feature rows show front-view tokens before and after the three self-attention layers in the FME camera pooler.}
  \label{fig:fme-examples}
\end{figure*}

\ifpubliccopy\Needspace{8\baselineskip}\fi
\paragraph{Recursive updates.}
From $\pi_0$ to $\pi_4$, PDMS rises by 0.14 as the number of correctors grows from one to five and the mean sample count per scene rises from 608 to 662. With five correctors and matched per-scene budgets, $\pi_4$ scores 96.28.

\ifpubliccopy\Needspace{7\baselineskip}\fi
\paragraph{Retrieval.}
In \cref{tab:ablation}(b), both methods draw from the same 32,332 training scenes under identical eligibility rules and sample 576 trajectories. Before rescoring, FME improves PDMS over random retrieval by 0.42 points (95\% paired bootstrap interval $[0.28, 0.59]$ over 44 logs). Zero-score scenes fall from 196.7 to 160.7 per seed.

% Public preprint: keep Table 2 immediately after the ablation text on page 8.
\begin{table}[!ht]
  \centering
  \caption{\textbf{DrivoR-Scale ablations on NAVTEST.}
    Bars show gains over the previous stage in (a) and over random retrieval in (b), computed before rounding.}
  \label{tab:ablation}
  \small
  \definecolor{GainBlue}{HTML}{679ACD}
  \definecolor{GainViolet}{HTML}{7F86BF}
  \definecolor{GainTrack}{HTML}{EAF0F6}
  \definecolor{TitleA}{HTML}{255A8D}
  \definecolor{TitleB}{HTML}{514F85}
  \definecolor{BandA}{HTML}{E0EEFC}
  \definecolor{BandB}{HTML}{F3F2FA}
  \setlength{\tabcolsep}{2.7pt}
  \setlength{\aboverulesep}{0pt}
  \setlength{\belowrulesep}{0pt}
  \renewcommand{\arraystretch}{1.36}
  % One shared, zero-based scale: 68 pt per point. Track length = 0.75 PDMS.
  \newcommand{\gainbar}[2]{%
    \leavevmode\rlap{\color{GainTrack}\rule[.55pt]{51pt}{4.8pt}}%
    \makebox[51pt][l]{\color{#1}\rule[.55pt]{#2\dimexpr68pt\relax}{4.8pt}}}
  \newcommand{\gaincell}[3]{%
    \gainbar{#1}{#2}& #3{+#2}}
  \newcommand{\gainsection}[4]{%
    \rowcolor{#1}\multicolumn{4}{l}{\color{#2}\rule[-2.9pt]{0pt}{13.6pt}\textbf{(#3)}\enspace#4}\\}
  \begin{tabularx}{\columnwidth}{Xccc}
    \toprule
    \rowcolor{white}
    \rule[-3.8pt]{0pt}{14.4pt}\textbf{Configuration} & \textbf{PDMS}$\,\uparrow$ &
    & $\boldsymbol\Delta$\textbf{PDMS}$\,\uparrow$\\
    \midrule
    \gainsection{BandA}{TitleA}{a}{Incremental ablation}
    DrivoR-Scale              & 94.59 & & ---\\
    + Initial Search          & 94.82 & \gaincell{GainBlue}{0.22}{\textnormal}\\
    + FME-Guided Search       & 95.41 & \gaincell{GainBlue}{0.60}{\textnormal}\\
    + RSC                     & 96.15 & \gaincell{GainBlue}{0.73}{\textnormal}\\
    + RSI (4 rounds)          & \textbf{96.28} & \gaincell{GainBlue}{0.14}{\textbf}\\
    \gainsection{BandB}{TitleB}{b}{Retrieval with 576 samples}
    Random Retrieval          & 94.99 & & ---\\
    FME Retrieval             & \textbf{95.41} & \gaincell{GainViolet}{0.42}{\textbf}\\
    \bottomrule
  \end{tabularx}
\end{table}

\ifpubliccopy\Needspace{9\baselineskip}\fi
\subsection{Qualitative Analysis}
\label{sec:retrieval-examples}

\paragraph{FME retrieval.}
The retrieval experiment in \cref{fig:fme-examples} ranks 35,306 training errors from the original DrivoR by MSE between 768-D FME vectors. The search excludes the query log and applies no speed or navigation filters. The human trajectories differ by 0.35\,m on average at the bend (MSE 0.0189) and 0.39\,m in traffic (MSE 0.0129).

\ifpubliccopy\Needspace{6\baselineskip}\fi
At each layer, PCA is fitted jointly to all four spatial maps. The top three components map to RGB \citep{murlabadia2026vjepa}. Colors are comparable only within a row. In the last row, both bends appear dark blue, both lead vehicles pink, and the adjacent SUV gray.

\begingroup
\setlength{\intextsep}{8pt plus 4pt minus 1pt}
% Single-column comparison on the left of page 9.
\begin{figure}[!ht]
  \centering
  \includegraphics[width=\columnwidth]{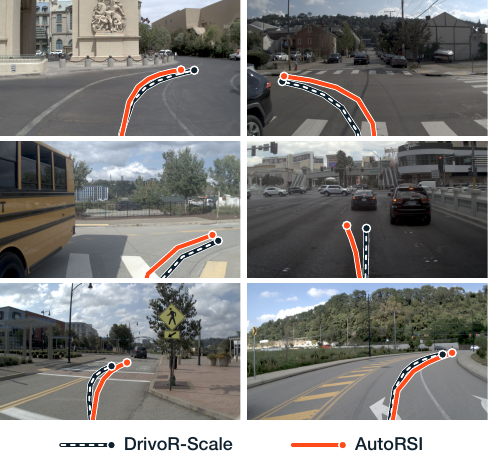}
  \captionsetup{skip=6pt}\caption{\textbf{Selected improvements on NAVTEST.}
  Each front view shows the projected plans from DrivoR-Scale and AutoRSI ($\pi_4$, seed 42). Dots mark the four-second endpoints.}
  \label{fig:plan-examples}
\end{figure}

\endgroup

\paragraph{Trajectory selection.}
In \cref{fig:plan-examples}, AutoRSI avoids an at-fault collision on the right turn and stays in the drivable area when pulling away beside the bus. Both changes raise simulated PDMS from 0 to 100 for all three seeds.

\FloatBarrier
\section{Conclusion}
\label{sec:conclusion}

AutoRSI enables an end-to-end planner to learn from its own decisions on a fixed set of driving logs. The Future Motion Encoder helps the planner identify which past experiences are relevant to a new scene. The planner uses verified trajectories from those scenes to guide its search and the same future motion representation to correct candidate scores. By revisiting the training scenes, each updated planner discovers better trajectories and reveals remaining selection errors. Both inform the next round of learning.

After four recursive updates, all three planners achieve a mean PDMS above 96 on NAVTEST. The highest mean score is 96.32.

With matched search budgets and equal numbers of score correctors, the additional benefit of recursion varies across planners and rounds. Future work will investigate when a new experience should change the current plan and when the planner should retain its original choice.

\bibliography{references}
\bibliographystyle{icml2027}

\end{document}